\pdfoutput=1
\documentclass[10pt,twocolumn,letterpaper]{article}
\usepackage{springphy-report}

\reportdate{2026-11-30}
\reportlogo{\includegraphics[height=\reportlogoheight]{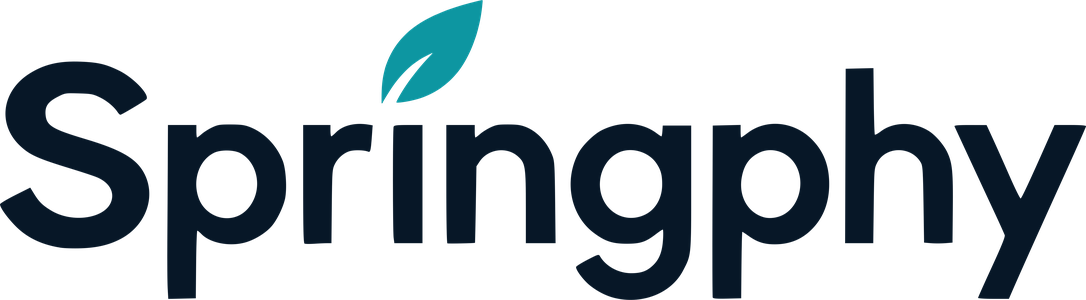}}
\reporttitle{From Sim to Real and Back: A Physics Simulator for FIRST Tech Challenge}
\reportshorttitle{From Sim to Real and Back: A Physics Simulator for FIRST Tech Challenge}
\reportauthors{Lening Li\textsuperscript{1} and Na Li\textsuperscript{1}}
\reportaffiliations{\textsuperscript{1}Springphy AI}
\reportnote{Ongoing technical report}
\reportfootnote{Code: \url{https://github.com/Springphy-AI/ftc-sim}. Project page: \url{https://springphy-ai.github.io/ftc-sim/}.}

\begin{document}
\makereporttitle

\begin{abstract}
For low-cost robots such as those of FIRST Tech Challenge (FTC), we argue that much of the gap between simulation and the real robot lies in the control stack between robot code and motors, not in the rigid-body dynamics. Motor velocity and position loops run in the REV hub's firmware, and every hardware call takes time, so code tuned in a simulator that leaves these out can meet a different loop rate and motor response on the robot. None of the FTC simulators we found documents a model of either. We present an open-source simulator that runs teams' own robot code, compiled unmodified, against models of the hub's firmware control loops, the time each hardware call takes and battery sag, over ODE4j rigid-body physics at a 1~ms step. At the default call costs, for example, one mecanum TeleOp loop (four encoder reads, an IMU read, four motor writes) is charged 10.5~ms, or 7.5~ms with bulk reads. Robots are described in JSON or imported from CAD, webcam frames are rendered for FIRST's own AprilTag processor, and each season's game is a replaceable pack. The call costs are still estimates, to be measured in a planned comparison with a physical robot.
\end{abstract}

\begin{figure}[t]
\centering
\includegraphics[width=\columnwidth]{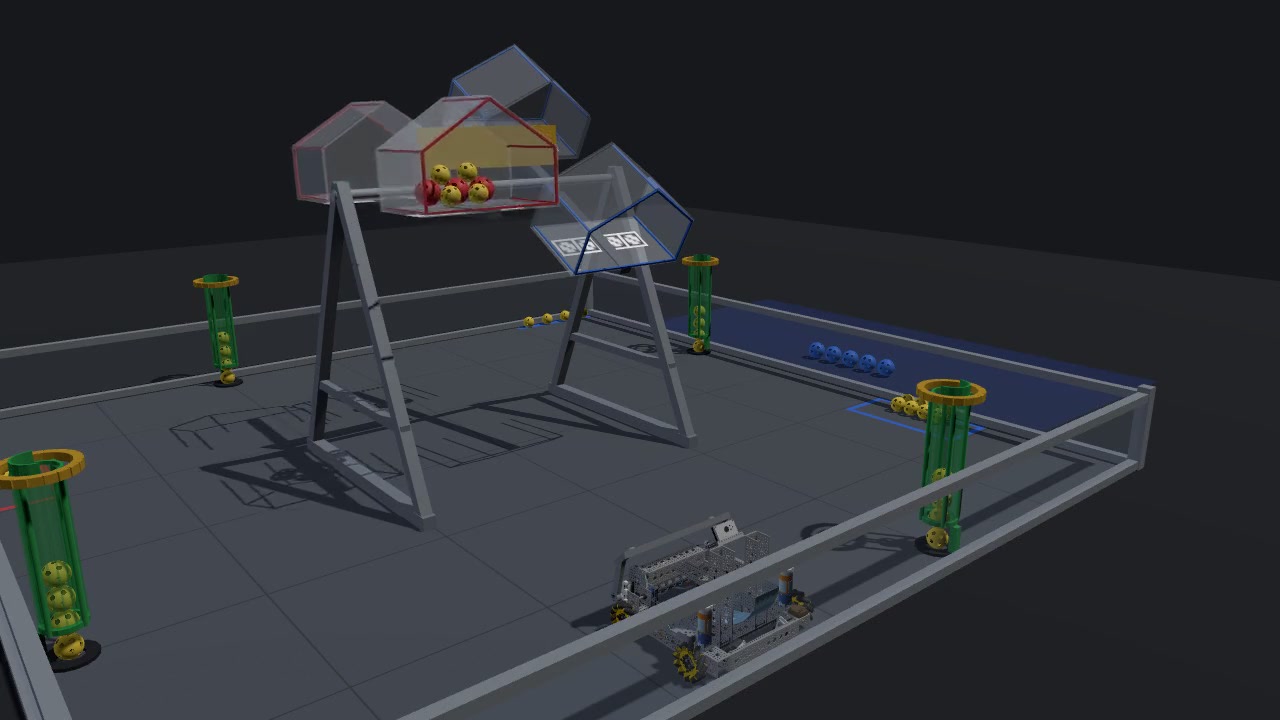}
\caption{\textbf{An FTC team's robot, imported from its CAD model, tips the red HIVE.} The bundled BIOBUZZ TeleOp
drives the robot, whose devices are named as in the examples. It shoots its 4 POLLEN into the red HIVE's open CELL,
which already holds 3 NECTAR; under the added weight the HIVE tips, as here, and empties the CELL onto the field. A
frame of the project page's video, recorded in real time; \cref{sec:field} describes how the HIVE is calibrated
against FIRST's field setup guide.}\label{fig:teaser}
\end{figure}

\section{Introduction}\label{sec:intro}

Every season, FTC teams build and program a new robot for a new game, and programmers rarely get much time with a working robot. For most of the build season the robot is partly assembled, several programmers share it, and the last hours before an event usually go to mechanical repairs. A simulator lets programmers write autonomous routines and tune control loops, and lets drivers practice, before the robot is finished or while it is being rebuilt.

\paragraph{FTC in brief.} An FTC robot is controlled by a REV Control Hub, often with an Expansion Hub, which drives the motors and servos and reads the sensors. Teams program it in Java against FIRST’s SDK \citep{first2026ftcrobotcontroller}. Each program is an OpMode, kept in the TeamCode module of an FtcRobotController project and usually built with Android Studio. A driver picks and starts OpModes on the Driver Station app and drives with gamepads. Two alliances of two robots play each match, which opens with a 30-second autonomous period.

Simulation is widely used in robotics \citep{choi2021simulation}, but behavior that works in simulation can fail on hardware when the model is wrong, a problem known as the reality gap \citep{jakobi1995noise,koos2013transferability}. Robotics developers use simulation for testing but name fidelity and setup cost as its main problems \citep{afzal2021simulation}, although many robot bugs can be reproduced in simulation \citep{timperley2018crashing}. For low-cost robots such as FTC's, we argue that much of this gap lies in the control stack between robot code and motors rather than in the rigid-body dynamics: motor velocity and position loops run in the hub's firmware, and every hardware call takes time, so code tuned in a simulator without them can meet a different loop rate and motor response on the robot. We therefore model the hub's control loops and hardware-call timing in most detail, alongside the drivetrain, motors, sensors and game elements; experiment E5 (\cref{sec:evaluation}) tests which of them matter.

Existing FTC simulators are mainly teaching tools (\cref{sec:related}). None that we found documents a model of the hub's firmware control loops or of hardware-call timing, and none models the 2026–27 game. Our simulator is built for the BIOBUZZ season (\cref{fig:teaser}). Because the game changes every year, the field and the game are kept out of the engine, in a season pack that can be replaced. Teams can also import their robot from the CAD model they already have instead of describing it by hand.

Our contributions are:

\begin{enumerate}
\item A physics simulation of the BIOBUZZ field and game, paced to real time: field structures, FLOWERS that robots take POLLEN out of, 56 game pieces with drag and rolling resistance, and bistable HIVES fitted to the four “Necessary” rows of FIRST’s calibration table. Each game is a season pack of data and a little Java, and DECODE (2025–26) runs as a second pack (\cref{sec:field}).
\item Robot models built from a JSON description or imported from CAD (STEP, or the Unified Robot Description Format, URDF): mecanum and tank drivetrains, datasheet motor models, mechanisms (intake, flywheel launcher, hood, arms, slides), battery sag, the REV hub's firmware control loops and the timing of hardware calls. Imported mechanisms are rigid bodies on joints, driven by the robot's motors and servos (\cref{sec:robots}).
\item Sensor and camera simulation: an inertial measurement unit (IMU), odometry pods, optical tracking, distance, color and touch sensors, and a software-rendered webcam whose frames go through FIRST's AprilTag pipeline (Sections~\ref{sec:robots}--\ref{sec:vision}).
\item Matches with up to four robots, and a browser Driver Station that works with real gamepads (\cref{sec:matches}).
\item Robots driven by teams’ own robot code, compiled unmodified against an SDK that adds nothing team code can use to FIRST's: of its 111 classes' 1,131 public and protected members, 1,116 are declared in FIRST's jars, with FIRST's constant values, and the other 15 are overrides of \code{Object}'s methods and constructors team code cannot call; all 41 of FIRST’s sample files bundled with the simulator compile. The code can be edited in the page, beside the field, and deployed from there to the physical robot through the project's own build, so far tested only against stand-ins for the build tools (\cref{sec:teamcode}).
\item A test suite of 34 test classes and 245 tests that runs on Windows, Linux and macOS and checks the stand-ins' behavior against FIRST's code (\cref{sec:verification}), and a protocol, not yet run, for measuring the simulation against a physical robot and field (\cref{sec:evaluation}).
\end{enumerate}

\section{Related Work}\label{sec:related}

General-purpose robot simulators have mature physics and sensor models but nothing specific to FTC's hardware, field or game. Existing FTC simulators cover the hardware and the game, but they are mainly teaching tools and use simpler physics.

\paragraph{General-purpose robot simulators.} Gazebo \citep{koenig2004gazebo}, Webots \citep{michel2004webots}, CoppeliaSim (formerly V-REP) \citep{rohmer2013vrep} and MuJoCo \citep{todorov2012mujoco} are widely used in research, and all four can import a robot described in URDF \citep{openrobotics2026urdf}, as our simulator can (\cref{sec:robots}). To use one with FTC code, someone has to write a bridge from the SDK's hardware classes to the simulator, as Team 6448 did for Webots in the 2021–22 season \citep{team6448ftcsimulator}.

\paragraph{FRC.} WPILib, the FIRST Robotics Competition library, can run a team's robot program on a desktop against simulated devices \citep{wpilib2026simulation}. Our design follows the same idea: the team's program runs as written, and only the hardware layer is simulated. FIRST provides no equivalent for FTC. WPILib also offers physics models of common mechanisms, among them flywheels, elevators, single-jointed arms, a differential drivetrain and battery sag \citep{wpilib2026physics}. Each models one mechanism, mostly as a linear state-space system with gravity added where needed; our simulator instead computes contacts between wheels, balls, field structures and other robots in one rigid-body world.

\paragraph{FTC simulators.} \Cref{tab:simulators} lists the FTC simulators we found, as their documentation and, where it is public, their source code describe them.

\begin{table*}[t]
\centering
\small
\caption{FTC simulators, as their documentation and public source code describe them, and this work.}\label{tab:simulators}
\begin{tabularx}{\textwidth}{@{}>{\raggedright\arraybackslash}p{3.2cm}>{\raggedright\arraybackslash}p{3.0cm}LL>{\raggedright\arraybackslash}p{1.0cm}@{}}
\toprule
\textbf{Simulator} & \textbf{Kind} & \textbf{Code it runs} & \textbf{Physics} & \textbf{Source} \\
\midrule
virtual\_robot & 2D desktop (JavaFX) & Java OpModes against ``an approximation of the FTC SDK'' & dyn4j (2D rigid bodies); kinematic drive, or motor torque in one robot & \citep{beta8397virtualrobot} \\
vr\_physics & 3D desktop (JavaFX), last updated 2020 & Java OpModes against ``an abridged approximation of the FTC SDK'' & ODE4j at 100~Hz for collisions; kinematic drive, capped by wheel friction & \citep{beta8397vrphysics} \\
Virtual Robot Simulator (VRS) & Beginner platform & Blocks and OnBot Java; a legacy Android Studio controller project & Not stated & \citep{virtualftc} \\
FTCSIM & Browser, by pixelpad.io with FIRST Robotics Canada & FTC Blocks or OnBot Java & Not stated & \citep{ftcsim2026} \\
Team 6448 FTCSimulator & Bridge to Webots & FTC API calls forwarded to Webots & Webots (ODE) & \citep{team6448ftcsimulator} \\
\textbf{This work} & Desktop engine, browser Driver Station & Unmodified TeamCode, Java 8, SDK 12.0 API verified against FIRST's jars; edited in the page or any editor, deployed to the robot from the page (not yet tried on a robot) & ODE4j at 1~kHz, hub firmware and bus timing & — \\
\bottomrule
\end{tabularx}
\end{table*}

The closest earlier work is vr\_physics \citep{beta8397vrphysics}, a 3D version of virtual\_robot that also uses ODE4j. It was last updated in December 2020, for that season's game, Ultimate Goal. In its source code, ODE4j handles collisions with the field and the game elements, but the robot is not driven through its wheels' contacts: at each 10~ms step, a kinematic mecanum model turns the change in the drive motors' encoder counts into the force and torque the chassis needs, limits each wheel's share to what friction allows, and applies the result to the chassis. A motor's speed follows its commanded power, with an optional lag, whatever the load. \code{RUN\_TO\_POSITION} is a fixed proportional controller, the PIDF methods of \code{DcMotorEx} throw an exception, and the distance sensors measure only to the field walls. Compared with it, we add the current season's field and game elements, mecanum wheels driven through anisotropic contact friction, motors with torque–speed curves, the hub's firmware control loops and hardware-call timing, more sensors, rendered webcams and multi-robot matches. Our SDK is also checked against FIRST's published jars (\cref{sec:teamcode}), where vr\_physics provides ``an abridged approximation of the FTC SDK''. The 2D virtual\_robot is still maintained: it now uses dyn4j, a 2D rigid-body engine, and has game pieces for three seasons up to 2023–24, DECODE's goals and ramps as fixed obstacles, and the BIOBUZZ field image without the game. Path visualizers such as MeepMeep \citep{bres2026meepmeep} draw planned trajectories but do not simulate the robot.

\paragraph{Editing and deploying.} VRS and FTCSIM run programs written in Blocks or OnBot Java (\cref{tab:simulators}). On a real robot, OnBot Java is edited in the Robot Controller's own web page and compiled on the robot, while an Android Studio project is built on a computer and installed on the robot with the Android Debug Bridge (ADB) \citep{android2026adb}. FTC Core, a Visual Studio Code extension, builds such a project with its own Gradle wrapper and installs it over ADB from inside that editor \citep{mallen2026ftccore}. Our page edits the files of the team's Android Studio project, so the same files run in the simulator and, through the project's own build, on the robot (\cref{sec:teamcode}).

\section{System Architecture}\label{sec:architecture}

\begin{figure*}[t]
\centering
\includegraphics[width=0.967\textwidth]{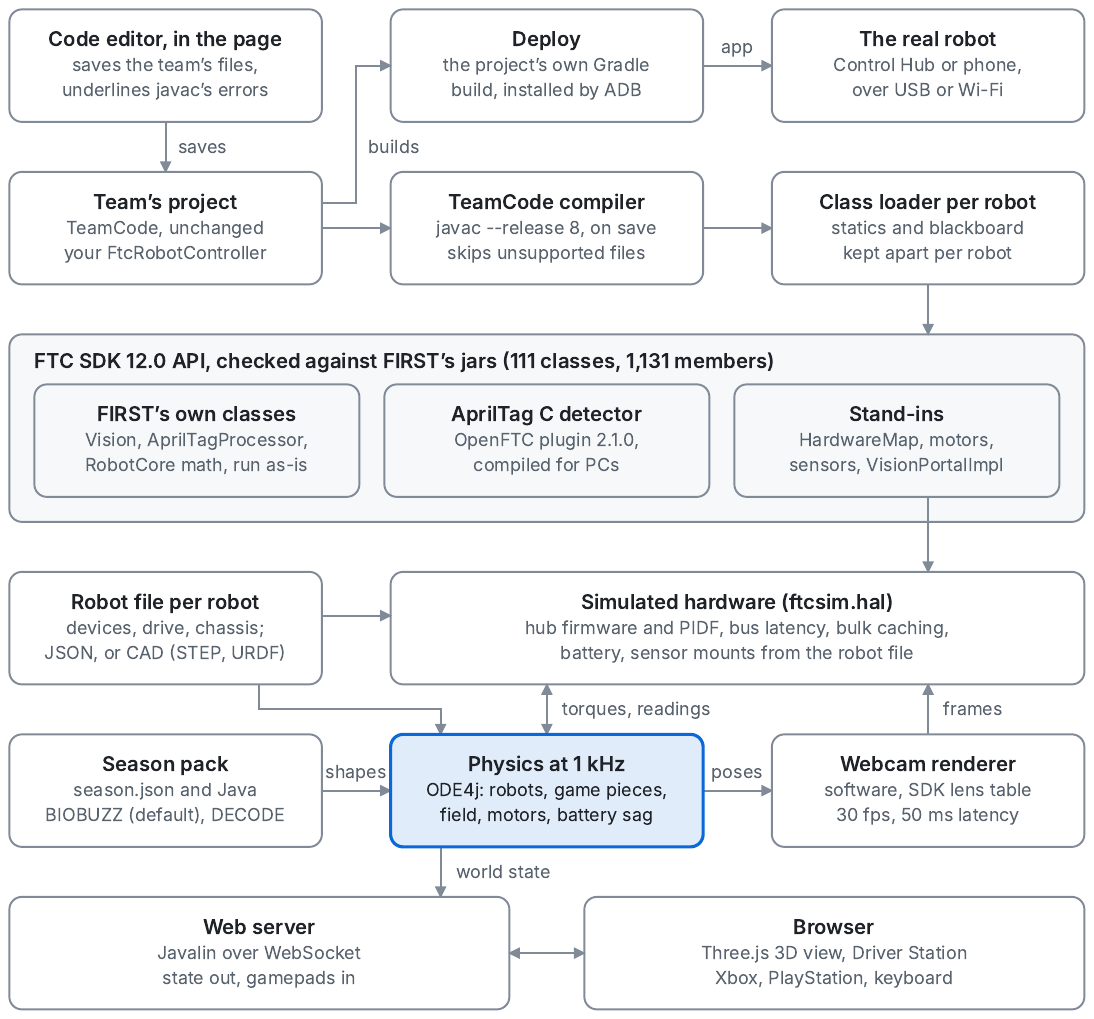}
\caption{\textbf{Every robot, sensor and camera reads from one 1~kHz physics world.} The top row leads back to the robot: the page's code editor saves the team's files, and deploy builds the same project for the real robot.}\label{fig:architecture}
\end{figure*}

The simulator is a single Java process plus a browser page. At its center is one physics world, stepped every millisecond (“Physics at 1~kHz” in \cref{fig:architecture}). Robots, sensors, cameras and the Driver Station all read from or write to it. Three inputs describe what is simulated: the team's project; a robot file for each robot, which can point at the robot's CAD model; and the season pack of the game being played. The top row of the figure leads back to the robot: the page's code editor saves the team's files, and deploy builds the same project for the physical robot.

TeamCode is read from the team's own FtcRobotController project \citep{first2026ftcrobotcontroller}. The simulator recompiles it whenever a file is saved and loads it with a separate class loader for each robot \citep{liang1998dynamic}. TeamCode can use only the SDK 12.0 API. Behind that API, FIRST's own classes run unmodified, and stand-in classes forward hardware calls to a simulated hardware layer. That layer exchanges motor torques and sensor readings with the physics engine \citep{smith2004ode,zaschke2026ode4j} every millisecond, except that distance, color and touch sensors are read every 5~ms.

The webcam renderer draws each camera's view from the physics state, and the frames go through the VisionPortal stand-in to FIRST's vision processors. A web server streams the world state to a Three.js \citep{threejs} page, which shows the 3D view and the Driver Station and sends gamepad input back. OpModes run on their own thread, separate from physics, and STOP interrupts them. The simulator writes to the team's project only when a file is saved in its code editor, and its deploy runs the project's own build (\cref{sec:teamcode}); teams who prefer can keep their usual editor and deploy as before.

The engine holds what stays the same from season to season: the field's tiles and perimeter, the physics, the robots, the SDK and the Driver Station. Everything that belongs to one game is in its season pack (\cref{sec:field}), which a command-line option selects; BIOBUZZ is the default.

\section{Field, Game Elements and Season Packs}\label{sec:field}

The simulated field follows the BIOBUZZ layout and holds its structures and 56 game pieces. The two HIVES are tuned to tip at the loads in the calibration table of FIRST's Event Field Setup Guide \citep{first2026fieldsetup}. The field and the game come from a season pack, and a second pack plays the 2025–26 game, DECODE.

\paragraph{Season packs.} A season pack is a folder holding a \code{season.\allowbreak{}json} file and, for what data cannot express, a few Java classes that are compiled with the simulator. The file describes the field as plain shapes: boxes, bars and cylinders for the structures, lines and polygons of tape, AprilTags with their centers and normals, and movers, which are parts that turn on a hinge. The physics, the webcam renderer and the browser's 3D view all build from the same shapes, so a new season needs no rendering code. A mover given a mass, center of mass, inertia and damping is a rigid body on a hinge that gravity, robots and balls move; a mover without mass moves only when the season's code turns it.

The file also lists the game pieces (diameter, mass, colors and counts, bounce, friction), the robots' starting spots and how one alliance's side maps onto the other's, how many pieces a robot may hold and its pre-load, and the human player's buttons, which the engine carries out. Where each piece starts can be data too, as in DECODE. The Java classes can add shapes computed from the data, among them shapes that stop robots but let balls through, and they run what data cannot describe: staging that follows rules, as BIOBUZZ's does, anything that has to happen at every physics step, and the counts in the Driver Station's top bar. The engine has no code for any particular game: BIOBUZZ's HIVES and their tipping, its FLOWERS and its staging rules are in the BIOBUZZ pack.

\begin{figure*}[t]
\centering
\includegraphics[width=0.981\textwidth]{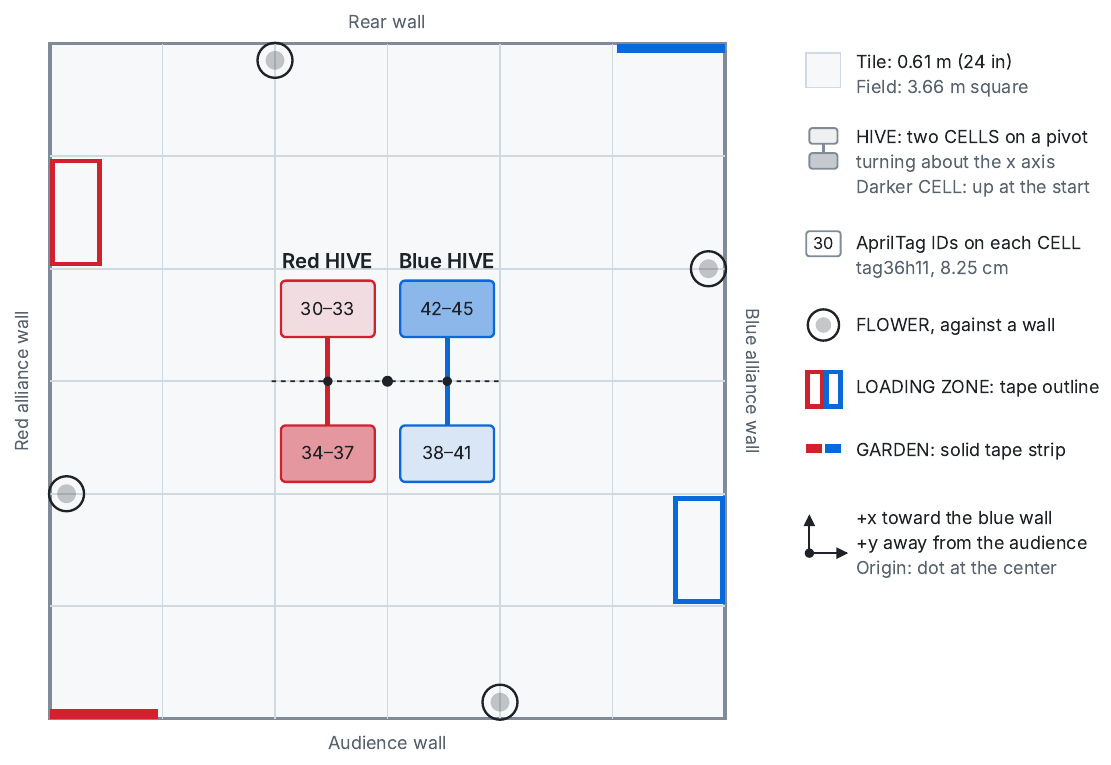}
\caption{\textbf{The field is the same after a half turn, with red and blue swapped.} Top view, to scale, drawn from the simulator’s field description file. Each CELL carries the IDs of its four AprilTags, and the darker CELL of each HIVE is the one that starts facing up. Turning the field half a turn about its center maps every red element onto its blue twin.}\label{fig:field-map}
\end{figure*}

\paragraph{Field.} The layout follows the Competition Manual \citep{first2026biobuzz} and is described in the BIOBUZZ pack (\cref{fig:field-map}). The field frame has its origin at the center of the field on the tiles, with +x toward the blue alliance wall, +y away from the audience and +z up. The physics world contains the tiles, the perimeter walls, the HIVE structure (two A-frames, the axle and the sign board), the two HIVES on their pivots, and the FLOWERS against the walls. The taped areas are on the floor: LOADING ZONES as outlines and GARDENS as solid strips along the walls. Color sensors detect them, and they appear in the 3D view and in webcam images. The HIVES carry the season's tag36h11 AprilTags (IDs 30–45), which tip with the HIVE.

\paragraph{Game pieces.} The field holds 40 POLLEN (7.1~cm) and 8 red and 8 blue NECTAR (9.1~cm), placed as in section~10.3.1 of the Competition Manual \citep{first2026biobuzz}. Loose balls roll and bounce, lose speed to air drag in flight and to rolling resistance on the tiles, and can be pushed by robots. Both kinds are perforated, like wiffle balls: the 3D view draws their holes, and the BIOBUZZ pack sets their rolling resistance to 0.12, three times the engine's default. A robot with an intake holds at most 4 balls (rule G407). A robot built from its robot file has a roller across its front that is solid to balls, so it pushes and bumps them, and while the roller turns at 15\% of its own free speed or more, whether a motor or a continuous-rotation servo drives it, it takes in a ball that comes within 5~cm of it; a CAD robot takes balls in at its own roller part (\cref{sec:robots}). A feeder passes them to a flywheel launcher, which throws them at about half the flywheel's surface speed and at an angle set by a hood servo.

\paragraph{FLOWERS.} Each of the four FLOWERS is an upright tube against the perimeter wall, built from boxes: a lower ring on the tiles, a middle ring above the Retrieval Opening, which faces into the field, then a funnel and a see-through tube up to the top opening, and a backstop. Balls collide with these parts, and so do a robot's roller and moving parts. Only the robot's chassis stops against one box around the FLOWER, which everything else passes through, so the low intake roller and an arm built to push POLLEN out both reach into the Retrieval Opening, as on the field. Four POLLEN start stacked single file in each FLOWER as free balls, and the weight of the stack holds the bottom one in place. A running intake takes the bottom POLLEN, and the roller of a full robot can bump it out. On the field, the POLLEN above then drop through the Retrieval Opening and roll out on their own. Simulated POLLEN are perfect spheres that would fall straight back into the lower ring, so the BIOBUZZ pack pushes each one that drops clear of the middle ring toward the front or sides at 0.5~m/s for half a second. ODE puts a ball that has come to rest to sleep, and it does not wake the ball when what holds it up moves away on its own: an arm that held up the top two POLLEN while it pushed the bottom two out left them floating in the tube when it swung back. Every 0.25~s, the simulator therefore wakes each sleeping ball that is off the tiles; one that is still held up goes back to sleep 0.2~s later. A NECTAR dropped into a FLOWER stops on the middle ring and holds in any POLLEN put in above it.

\begin{figure*}[t]
\centering
\includegraphics[width=0.874\textwidth]{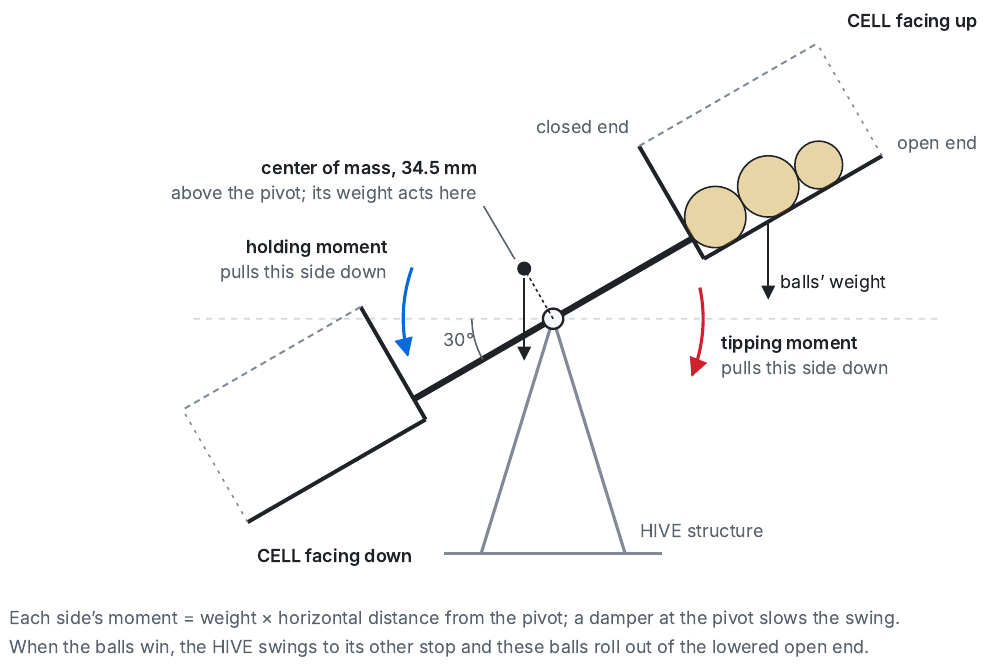}
\caption{\textbf{A HIVE tips when the balls’ moment beats its own holding moment.} Side view along the pivot axis, rear CELL up against its 30° stop; center-of-mass offset drawn larger than scale. The HIVE’s weight acts at its center of mass, slightly toward the lower side of the pivot, and holds it on its stop. Balls at the closed end of the upward CELL pull the other way; the curved arrows show which side each moment pulls down.}\label{fig:hive-seesaw}
\end{figure*}

\paragraph{HIVE model.} Each HIVE is a mover with mass: a rigid body on a pivot, limited by stops at $\pm$30° (\cref{fig:hive-seesaw}). It has two CELLS, closed at the pivot end and open at the outer end. A real HIVE stays in either position until enough weight lands in the CELL that faces up. The model gets this behavior from its mass distribution alone. The center of mass sits slightly above the pivot, so gravity holds the HIVE against whichever stop it rests on. Balls at the back of the upward CELL produce a moment in the other direction, and once it exceeds the holding moment the HIVE tips, slowed by a viscous damper.

\paragraph{Calibration.} The tipping point is set by one parameter, the height of the center of mass above the pivot. At 32.3~mm the model met the guide's ``Preferred'' rows, but 2 POLLEN launched by a robot onto 3 NECTAR could tip it, which the ``Necessary'' rows rule out. At 34.5~mm it meets every ``Necessary'' row (\cref{tab:hive}). We then swept the robot's distance from the CELL's open end (0.51 to 0.81~m), its launcher power and its hood angle, with the 3 starting NECTAR in the CELL. Both of 2 launched POLLEN landed in the CELL at 46 of 144 settings. At 41 of these the HIVE held, and where a 3rd POLLEN also landed, it tipped the HIVE at 30 of 31 settings. At the other 5, the first 2 POLLEN tipped it: the model meets the ``Necessary'' rows for tossed balls, but launched balls can still tip it one ball early (\code{HiveLaunchSweep}). The sweep was run before the change to the battery model in \cref{sec:robots}, which lets an open-loop launcher throw a little farther at partial power, and has not been run again.

\begin{table}[t]
\centering
\footnotesize
\caption{The simulated HIVE against the tipping table of FIRST's Event Field Setup Guide \citep{first2026fieldsetup}.}\label{tab:hive}
\begin{tabularx}{\columnwidth}{@{}LLLL@{}}
\toprule
\textbf{Already in the upward CELL} & \textbf{Ball added} & \textbf{Guide row} & \textbf{Simulated HIVE (34.5~mm)} \\
\midrule
3 NECTAR + 1 POLLEN & 1 POLLEN, tossed & Necessary: no tip & No tip \\
6 POLLEN & 1 POLLEN, tossed & Necessary: no tip & No tip \\
3 NECTAR + 2 POLLEN & 1 POLLEN, tossed & Necessary: tips & Tips \\
7 POLLEN & 1 POLLEN, tossed & Necessary: tips & Tips \\
3 NECTAR + 2 POLLEN & 1 POLLEN, placed gently & Preferred: tips & No tip (deliberately stiffer) \\
7 POLLEN & 1 POLLEN, placed gently & Preferred: tips & No tip (deliberately stiffer) \\
\bottomrule
\end{tabularx}
\end{table}

We chose 34.5~mm because robot-launched balls are what a team sees in a match. The cost is that the model is stiffer than the guide's two gentler, hand-placed ``Preferred'' rows. Near the threshold the damper slows a tip, and the HIVE can creep off its stop for several seconds before it swings over. \code{HiveTipTest} checks every row of the table. The parameter was chosen to fit these rows, so the match holds by construction: the test guards against regressions but does not validate the model. Experiment E4 does that with loads and launches that were not used for tuning.

\paragraph{A second season: DECODE.} To check that a season can be swapped, we built a pack for DECODE, the 2025–26 game, from its Competition Manual \citep{first2025decode} and FIRST's field CAD. It uses DECODE's own field coordinates, with +x toward the audience. These are also the coordinates of the SDK's DECODE tag library, so a robot that localizes from AprilTags gets the field positions it would get on the real field. \Cref{tab:seasons} compares the two packs. An ARTIFACT that drops into a DECODE GOAL rolls down the RAMP and waits at the GATE, a mover with mass. A robot pushing the GATE's paddle toward the wall empties the RAMP, and gravity closes the GATE again. The OBELISK is a mover without mass; the pack's code turns it to a random MOTIF at every reset. The code also counts, for each GOAL, the ARTIFACTS that went through its SQUARE, those on its RAMP and how many RAMP places match the MOTIF, but it does not compute a score. The GOALS' insides, the RAMP rails (a flat plate) and the GATE lever are simplified from the CAD, and the ARTIFACT's mass (75~g, from AndyMark's listing) and bounce are estimates.

\begin{table}[t]
\centering
\footnotesize
\caption{What the two season packs contain.}\label{tab:seasons}
\begin{tabularx}{\columnwidth}{@{}>{\raggedright\arraybackslash}p{1.45cm}LL@{}}
\toprule
\textbf{Pack contents} & \textbf{BIOBUZZ (2026–27)} & \textbf{DECODE (2025–26)} \\
\midrule
Field frame & +x toward the blue alliance wall & +x toward the audience \\
Structures & HIVE structure; 4 FLOWERS that POLLEN can be taken out of; 2 HIVES (movers with mass) & 2 GOALS with RAMPS and SQUARES; 2 GATES (movers with mass); the OBELISK (mover without mass) \\
Game pieces & 40 POLLEN (7.1~cm); 8 red and 8 blue NECTAR (9.1~cm) & 36 ARTIFACTS (12.7~cm): 24 purple, 12 green \\
Each robot & Holds 4; pre-load 4 POLLEN & Holds 3; pre-load 2 purple, 1 green \\
AprilTags & 30–45, on the HIVES & 20 and 24 on the GOALS; 21–23 on the OBELISK \\
Human player & Adds one NECTAR to the LOADING ZONE & Adds one purple or green ARTIFACT to the LOADING ZONE \\
Java in the pack & 6 files (827 lines): HIVES and their tipping, FLOWERS, staging, top-bar counts & 2 files (194 lines): MOTIF, GOAL counts \\
Tests & \code{GameElementsTest}, \code{HiveTipTest}, \code{ExampleOpModesTest}, \code{SeasonsTest}, \code{MultiRobotTest}, \code{AprilTagVisionTest}; most other tests also run on this field & \code{SeasonsTest} \\
\bottomrule
\end{tabularx}
\end{table}

\section{Robots and Hardware}\label{sec:robots}

We want gains and timings tuned in simulation to carry over to the robot. Most of the modeling effort therefore goes into the drivetrain, the motors, the hub's firmware and the timing of hardware calls, and little into visual detail.

\paragraph{Robot description.} Each robot is described in a JSON file. The file sets the chassis size, mass and color, and the drive: its type (\code{mecanum}, six-wheel drop-center \code{tank}, or four-wheel skid-steer \code{tank4} with two or four motors), wheel diameter, wheelbase, track width, motor model and external gear ratio, and which side's motors are mounted mirrored (left, right or none), which is the side the team's code reverses. It also sets the IMU's mounting and lists every device with its name, mounting position and orientation. A mechanism motor drives a load: a roller, a flywheel, an arm with gravity and hard stops, or a slide. A device can take a role (\code{intake}, \code{feeder}, \code{launcher}, \code{hood}) that connects it to game-piece handling (\cref{sec:field}). The default robot is an 18~in mecanum robot with goBILDA 312~rpm motors, 104~mm wheels, odometry pods, sensors, and a BIOBUZZ intake and launcher. A tank robot with an arm and claw is included for the classic FTC samples. A robot file can also give its own starting spot for each season, as the bundled BIOBUZZ Parking autonomous expects, and the spots where the balls it holds are drawn, such as its hopper floor (only the drawing changes). It can point at the robot's CAD model instead, as described below.

\begin{table*}[t]
\centering
\small
\caption{The model's main parameters, where each value comes from, and the experiment that will test it.}\label{tab:params}
\begin{tabularx}{\textwidth}{@{}>{\raggedright\arraybackslash}p{3.0cm}L>{\raggedright\arraybackslash}p{4.4cm}>{\raggedright\arraybackslash}p{1.4cm}@{}}
\toprule
\textbf{Parameter} & \textbf{Value} & \textbf{Source} & \textbf{Tested by} \\
\midrule
Physics step & 1~ms; at most 250 steps of catch-up & Design choice & E6 \\
Hub command time & 1~ms per command & Estimate, not measured & E1, E5 \\
I2C read time & 2.5~ms per read & Estimate, not measured & E1, E5 \\
Battery & 13.2~V open-circuit, 0.06 $\Omega$, 30~ms lag, 7~V floor & Estimate & E1, E5 \\
Drive motor, default robot & goBILDA 5203 at 312 rpm free, 24.3~kg·cm stall torque, 9.2~A stall, 0.25~A free & Vendor datasheet & E1 \\
Mecanum friction & $\mu$ 0.9 along the roller axis, 0.04 across; slip 0.002 & Estimate & E1, E5 \\
HIVE & 2.5~kg; center of mass 34.5~mm above the pivot; damping 0.35~N·m·s/rad & Mass and damping estimated; center of mass fitted (\cref{sec:field}) & E4 \\
Balls & Drag coefficient 0.5; rolling resistance 0.04 (BIOBUZZ: 0.12); launched at 0.5 of the flywheel’s surface speed & Estimate & E4 \\
Intake roller (robot file) & 3~cm radius, 4~cm ahead of the chassis; takes in a ball within 5~cm of its surface & Estimate & E4 \\
FLOWER roll-out & 0.5~m/s for 0.5~s, within 100° of the Retrieval Opening's direction & Estimate & E4 \\
Webcam & 30 frames/s, 50~ms latency; lens from the SDK calibration table & Defaults; lens from FIRST & E3 \\
CAD links & Mass spread by volume unless set; servo stall torque 2.5~N·m; slide spool 38~mm & Defaults, set per link & E5 \\
ARTIFACT (DECODE) & 75~g; bounce 0.3 & Estimate; mass from AndyMark's listing (0.165~lb) & — \\
\bottomrule
\end{tabularx}
\end{table*}

\paragraph{Rigid-body engine.} We use ODE4j 0.5.4 \citep{zaschke2026ode4j}, a pure-Java port of the Open Dynamics Engine \citep{smith2004ode}, run in-process with a fixed 1~ms step, paced to the wall clock. If the host falls more than 250 steps behind, simulated time is allowed to slip instead of running faster to catch up. On an overloaded computer the physics then lags the wall clock that OpModes measure time with, so results can depend on the computer. In published comparisons, ODE is less accurate than MuJoCo on robotics tasks \citep{erez2015simulation,collins2021review}. That is acceptable for a wheeled robot on flat tiles, and a pure-Java engine keeps the simulator in a single Java virtual machine (JVM) process with no native physics library.

\paragraph{Speed.} A first run of E6 (\cref{sec:evaluation}) timed the BIOBUZZ field with all 56 game pieces on one desktop computer (AMD Ryzen 9 5900X, 12 cores, Windows 11, Java 21), each robot driving back and forth in arcs with its intake and launcher running. With robots described by hand, the physics ran at 3.0 times real time with one robot, 2.4 with two and 2.0 with four: a 1~ms step took 0.33 to 0.50~ms. Robots imported from CAD ran at 2.9, 2.3 and 1.7 times real time. One webcam frame took about 2~ms to render at 320$\times$240, 5 to 7~ms at 640$\times$480 and 23 to 29~ms at 1280$\times$720, and while a camera rendered frames back to back, the physics kept to the wall clock without skipping a step. Slower computers, laptops in particular, have not been measured, and these timings predate the changes to the battery and to loop timing described below; E6 has not been run again since.

\begin{figure*}[t]
\centering
\includegraphics[width=0.820\textwidth]{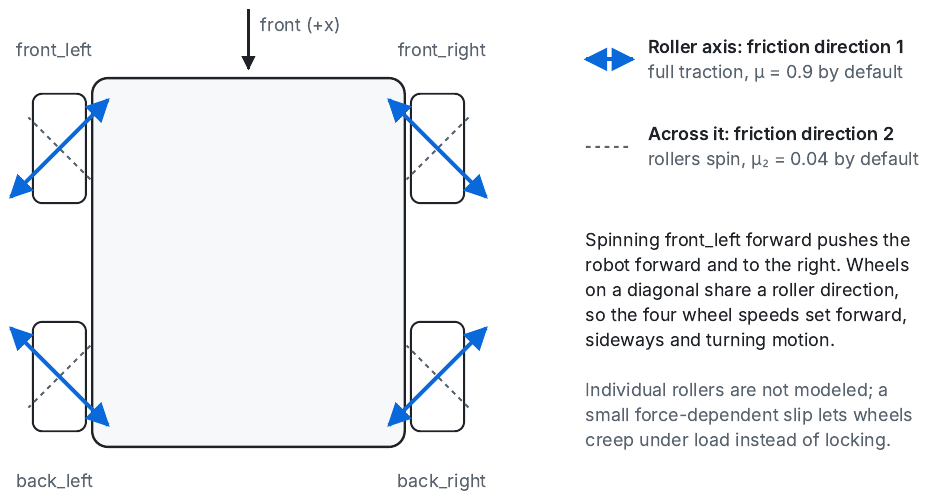}
\caption{\textbf{Each mecanum wheel grips only along its roller axis.} Top view of the simulated chassis, front up; directions from the robot model’s wheel setup. The solid double arrow on each wheel is the direction it grips, ODE’s first friction direction; the dashed line is the direction its rollers spin freely.}\label{fig:mecanum-grip}
\end{figure*}

\paragraph{Drivetrain.} The chassis is a box, and each wheel is a separate body on a hinge joint. A wheel's inertia about its axle includes the motor rotor's inertia reflected through the gearbox, which is the larger part. Wheels driven by one motor, as in the six-wheel tank, share that motor's rotor; giving each wheel a whole rotor had made the tank robot accelerate and turn about 13\% too slowly. A mecanum wheel's rollers transmit force only along the roller axis \citep{ilon1975wheels,muir1987kinematic}. Instead of modeling individual rollers, each wheel contact sets ODE's first friction direction to the roller axis in the chassis frame and makes the perpendicular direction nearly frictionless (\cref{fig:mecanum-grip}). Gazebo users model mecanum wheels the same way \citep{gazebo2023mecanum}. A force-dependent slip term stands in for tread and roller compliance, so the wheels creep slightly under load instead of locking against each other. The six-wheel drop-center and four-wheel skid-steer drives use traction wheels plus omni wheels.

\paragraph{Motors.} Each motor follows a straight-line torque–speed curve through the free speed, stall torque, and stall and free current in its vendor's datasheet. Rotor inertias are our estimates, and the REV HD Hex's geared stall torque assumes a gearbox that is 90\% efficient. Models are included for goBILDA 5203 motors at all ratios, the REV HD Hex and Core Hex, NeveRest and TETRIX. Gearbox losses are a small viscous term plus smoothed Coulomb friction. In BRAKE mode the windings are shorted; in FLOAT mode they are left open.

\paragraph{Battery.} Terminal voltage is the open-circuit voltage minus the internal resistance times the current the motors draw, with a 30~ms lag. A motor draws its winding current times its duty cycle, which is what the hub's H-bridge passes, plus its losses. A motor braking at zero power circulates its current through the bridge and draws none, and a motor turned backward does not charge the battery; \code{getCurrent()} still reports each motor's own winding current. Hard acceleration therefore pulls down the voltage seen by every motor and by the robot code's own battery reading, and braking does not.

\paragraph{Hub firmware.} On a REV hub, the motor control loops run in the hub's firmware, not in the team's code. We implement the same modes: \code{RUN\_\allowbreak{}WITHOUT\_\allowbreak{}ENCODER}, \code{RUN\_\allowbreak{}USING\_\allowbreak{}ENCODER} with velocity PIDF (proportional, integral, derivative and feedforward) control, \code{RUN\_\allowbreak{}TO\_\allowbreak{}POSITION}, \code{STOP\_\allowbreak{}AND\_\allowbreak{}RESET\_\allowbreak{}ENCODER}, \code{setVelocity}, user-set PIDF coefficients and over-current reporting through \code{isOverCurrent}. As on the REV hub, the integral and derivative terms are counted in 50~ms hub control cycles, though the simulator updates them at every 1~ms step. Anti-windup \citep{astrom2008feedback} pauses integration while the output is saturated in the direction of the error and limits the integral term to half power. Encoder counts carry over from one OpMode to the next. As in the SDK's code, setting the mode a motor already has does nothing, \code{setVelocity} switches the motor to \code{RUN\_\allowbreak{}USING\_\allowbreak{}ENCODER}, a new power or mode enables a disabled motor, and a NaN power or velocity counts as zero. Each OpMode starts with the motor type configured on each port and the hub's default PIDF coefficients.

\begin{figure*}[t]
\centering
\includegraphics[width=0.941\textwidth]{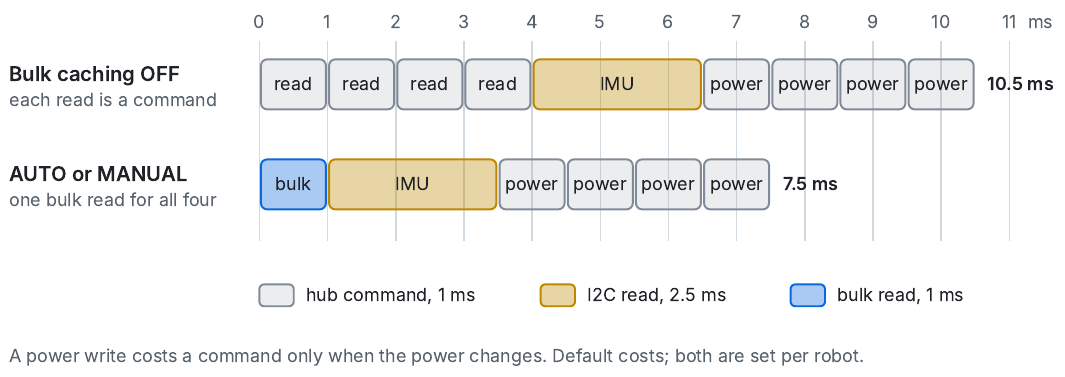}
\caption{\textbf{At the default costs, bulk reads cut this control loop from 10.5~ms to 7.5~ms.} One loop: read 4 drive encoders, read the IMU heading, set 4 changed motor powers.}\label{fig:loop-timing}
\end{figure*}

\paragraph{Bus timing.} On the robot, every hardware call is a message to a hub over USB or RS-485, so a control loop's period depends on how many calls it makes. The simulator adds a delay for each call, by default 1~ms per hub command and 2.5~ms per read over the I2C sensor bus. It also implements the SDK's bulk-caching modes (\code{OFF}, \code{AUTO}, \code{MANUAL}), so code that uses bulk reads gets shorter loop times in simulation, as it does on the robot (\cref{fig:loop-timing}). As in the SDK, an iterative OpMode sleeps 1~ms after every \code{init\_loop()} and \code{loop()}, so a loop takes its own time plus about a millisecond. The sleep has to be \code{Thread.sleep}: on Windows, a parked thread waits for the next tick of the 15.6~ms system timer, which had made iterative OpModes loop about 65 times a second instead of about 250. The physics loop, the bus delays and the webcams pause in the same way, so on Windows the simulator also keeps one thread in an endless \code{Thread.sleep}, which holds the system timer at 1~ms for the whole process; otherwise the physics stepped in bursts of about 16 steps every 15.6~ms. On Windows, a test checks that the physics loop pauses about a millisecond between passes. The test runs only there: on Linux and macOS the length of a pause is up to the kernel, not the simulator, and on GitHub's shared macOS machines the median pause was sometimes 5.5~ms.

\Cref{fig:loop-timing} adds up what the simulator charges for one loop of a mecanum TeleOp at the default costs: 10.5~ms, about 95 loops per second, without bulk reads and 7.5~ms, about 133 per second, with them; an iterative OpMode adds its 1~ms sleep to each loop. Each block is one hardware call, and its width is the time charged for it. How long these calls take on a robot is for E1 and E5 to measure.

\paragraph{Sensors.} The Control Hub IMU reports yaw, pitch, roll and angular rates in the frame given by its declared mounting. The goBILDA Pinpoint computes its own odometry from the pod offsets, resolution and directions set in code. We also model the SparkFun Optical Tracking Odometry Sensor (OTOS), the REV 2~m distance sensor (by raycasting), the REV Color Sensor V3 (which reads tape and tiles), touch sensors, analog inputs (a set voltage, or an absolute encoder on a servo or motor), LEDs and the REV Blinkin LED driver (shown in the device panel), and battery voltage. The IMU's angles come from FIRST's own orientation classes and quaternion helper, fed with the quaternion the chip would measure for the robot's motion and its real mounting. If the mounting declared in code is wrong, the readings are wrong in the same way they would be on the robot. As on the robot, the IMU keeps a \code{resetYaw()} zero from one OpMode to the next, the distance sensor reads 8190~mm and the color sensor's distance 6~in when nothing is in range, the OTOS reports in whichever unit it is asked for, and a servo reads 0 until its first position is set.

\begin{figure}[tb]
\centering
\includegraphics[width=0.449\textwidth]{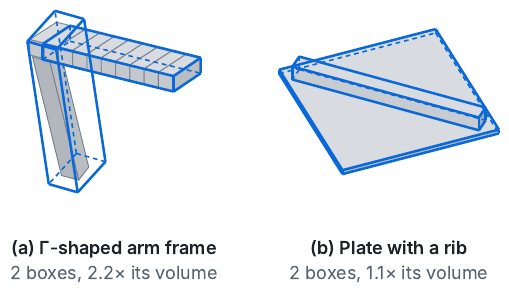}
\caption{\textbf{The smallest boxes that hold each part.} The two parts \code{CadImportTest} checks, drawn to one scale with the boxes the simulator fits to them; hidden box edges are dashed. (a) An arm frame shaped like a \(\Gamma\), its bar modeled in 10 pieces and its leg leaning 20°: one box along the leg and one along the bar, together 2.2 times the part's volume. (b) A 200~mm square plate with a rib across its diagonal: one box flush with the plate and one along the rib.}\label{fig:collision-boxes}
\end{figure}

\begin{figure*}[t]
\centering
\includegraphics[width=1.000\textwidth]{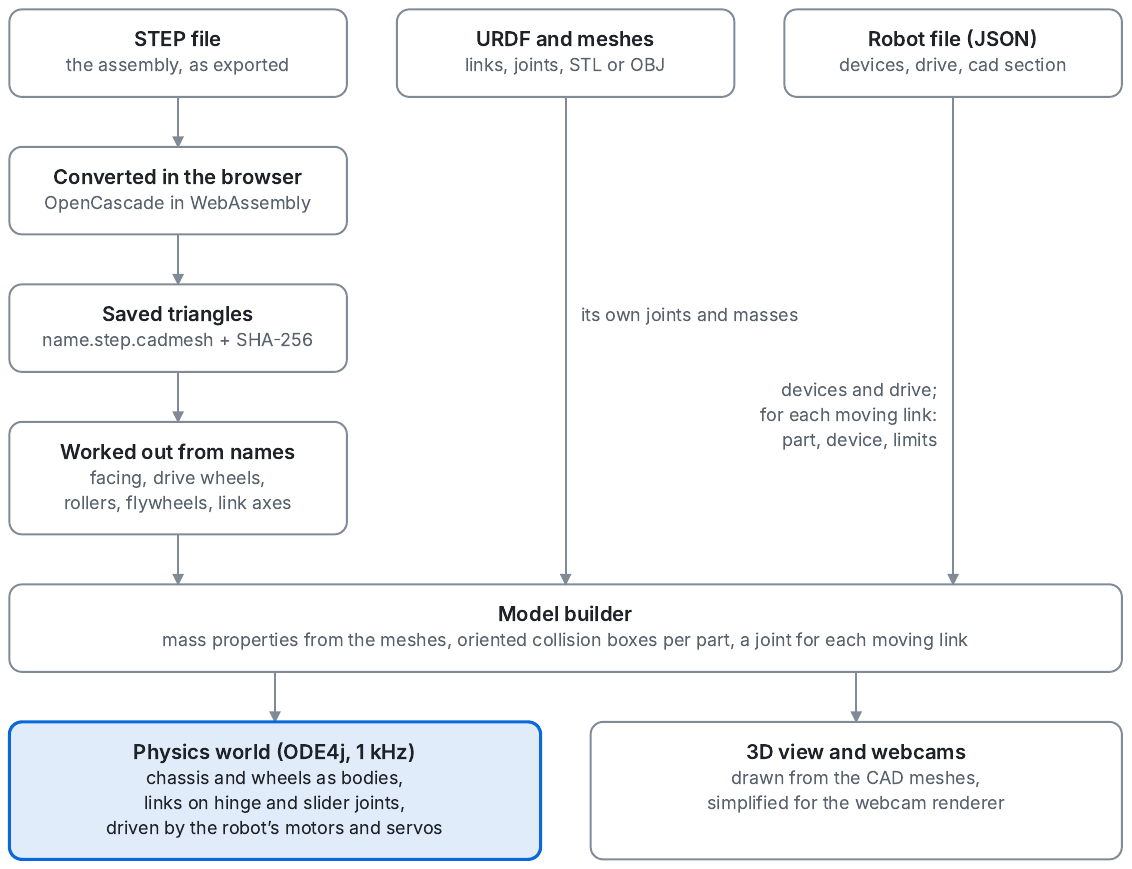}
\caption{\textbf{The CAD gives the shape and mass, the robot file the devices and limits.} A STEP file goes down the left column: the browser converts it once, and the simulator works out the rest from the saved triangles and the part names. A URDF skips those steps because it already has joints and masses. Either way, the robot file adds the devices and, for each moving link, the part, its device and its limits.}\label{fig:cad-import}
\end{figure*}

\paragraph{Robots from CAD.} Instead of a box chassis with load models, a robot file can point at the robot's CAD model: a STEP file \citep{iso2016step}, the format CAD programs use to export assemblies, or a URDF \citep{openrobotics2026urdf} with its meshes, which exporters for Onshape, Fusion 360 and SolidWorks write \citep{rhoban2026onshape,syuntoku2026fusion2urdf,ros2026swurdf}. The robot then looks like its CAD in the 3D view and in other robots' webcams and takes its mass properties and collision shape from the CAD (\cref{fig:collision-boxes}). Its arms, slides, hoods and claws become rigid bodies on hinge and slider joints, driven by its motors and servos (\cref{fig:cad-import}). The devices, their mountings and the drive wheels' grip still come from the robot file, so TeamCode finds the same hardware.

\begin{figure*}[t]
\centering
\includegraphics[width=1.000\textwidth]{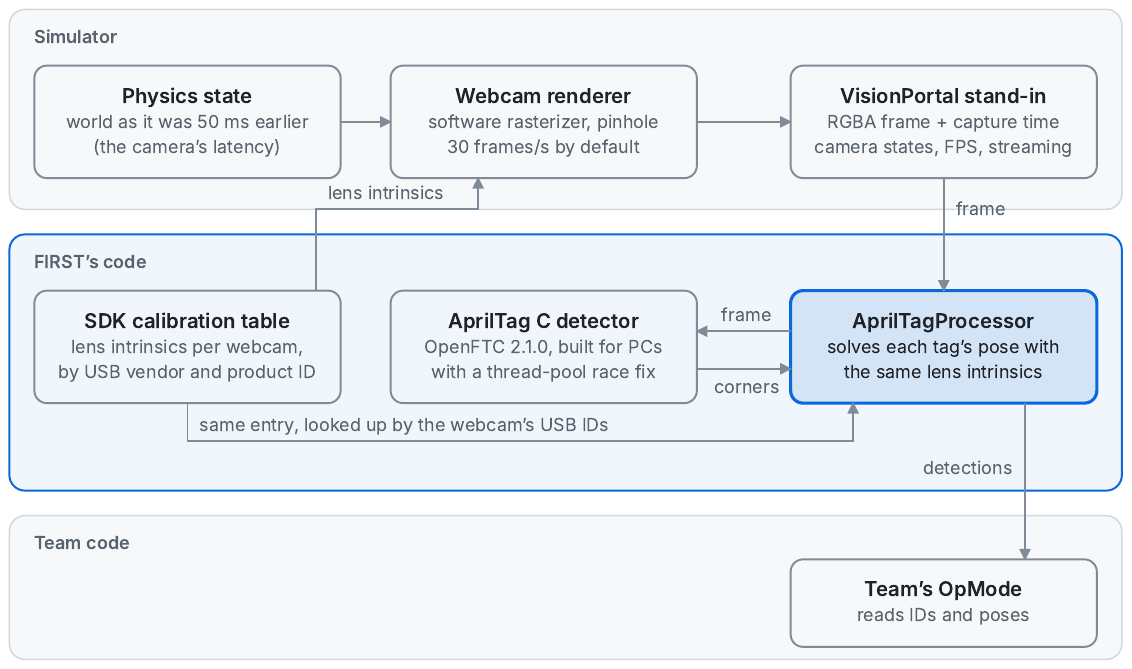}
\caption{\textbf{Only the image is simulated: FIRST’s code finds the tags and solves their pose.} One webcam frame, from the physics state to the detections a team’s OpMode reads. Only the top band is the simulator’s code; the middle band is FIRST’s: its Java classes run unmodified, and its AprilTag C detector is built from the same source for PCs, with a fix for a race in its thread pool. The renderer and FIRST’s AprilTagProcessor take the lens from the same calibration-table entry, so the image and the pose solver agree on it.}\label{fig:vision-pipeline}
\end{figure*}

\paragraph{Reading a STEP file.} OpenCascade compiled to WebAssembly (occt-import-js 0.0.23 \citep{kovacs2026occt}) converts the STEP file to triangles in the browser. Its heap is limited to 2~GB, which a whole competition robot can fill: one exported from Onshape, a 148~MB STEP file with 1,429 parts, came out with every part empty. For such files a script converts the STEP file with native OpenCascade (the cadquery-ocp Python package) into the same saved format, and a conversion without triangles is refused with a pointer to that script. The triangles are saved next to the STEP file with its SHA-256 hash, so a file is converted again only when it changes. From the triangles and the part names, the simulator works out which way is up and which is the front (up from the drive wheels, found by their names or listed in the robot file, which are level and below the robot; the front from the intake or from parts named \emph{front}), which parts are drive wheels (parts named like \emph{wheel}, \emph{mecanum} or \emph{omni} that touch the floor), and which rollers and flywheels each motor turns (round parts named like the device). A STEP file does not say how a part moves, so each arm, slide or hood needs one entry in the robot file: its part name, its device, whether it slides, and its limits if it has any. A turning link's axis is taken from a round part named like a shaft, axle, pivot or hinge that is in it or touches it; a slide moves along its longest dimension unless the entry names the part to slide along. A team can also drop a STEP file on the Driver Station page, which writes a robot file with the devices and drive of the robot in use.

\paragraph{Bodies and joints.} Each part's volume, center of mass and inertia are computed from its triangle mesh by summing signed tetrahedra with their apex at the middle of the part's own bounds, so an open part, such as a decal or a surface body, does not gain volume the farther it sits from the robot's origin. A conversion too big for Java's memory leaves the robot on its robot file's numbers, with a message, instead of stopping the simulator. For a STEP robot, the mass given in the robot file is spread over the parts by volume unless a link has its own mass; a URDF's masses can be scaled to the robot's total mass. A motor drives its joint through its torque curve and gearbox, and its encoder counts the joint's motion. A positional servo pulls its joint toward the horn angle with at most its stall torque (2.5~N·m unless set), so a heavy or blocked link lags or stalls. For the webcam renderer, other robots' meshes are simplified by vertex clustering when they have many triangles \citep{rossignac1993multi}.

\paragraph{Collisions.} Each part collides through boxes fitted to its triangles, in the manner of OBBTree \citep{gottschalk1996obbtree} (\cref{fig:collision-boxes}). A box starts along the principal axes of the part's vertices, which fit a long part well. A part about as wide as it is long has no clear long axis, though, and its principal axes can come out diagonal: the box along them then reaches past the part's sides, and a plate flush with the robot's side had pushed the robot off a wall it started against. So the box is also turned about each of its three axes to the smallest rectangle around the part seen along that axis, which has a side on an edge of the outline's convex hull \citep{freeman1975determining,andrew1979another}, and the smallest of these boxes is kept. It is not the smallest box over all orientations, which takes time cubic in the number of vertices to find \citep{orourke1985finding}. A part is cut in two where the two halves' boxes together take at most 70\% of the whole one's volume. The cut is tried across each of the box's three axes, a quarter, half and three quarters of the way through the part's triangles, and the halves are cut again in the same way, up to 16 boxes per part. An arm frame shaped like a \(\Gamma\) thus gets one box for its leg and one for its bar (\cref{fig:collision-boxes}a). One box around both is 11 times the part's volume, and on a team's robot its empty corner hit a FLOWER's ring that the real arm passes over. Parts under 2~cm across, such as screws and nuts, get no box.

Odometry wheels get none either, though they are drawn and weighed with the chassis. A real odometry pod is sprung, so in the CAD its wheel sticks out a little below the drive wheels, 1~mm on a goBILDA pod. As rigid parts, two such pods held a mecanum robot up off its drive wheels: at half power it drove 0.06~m and turned 52° in a second, where without them it drove 0.76~m straight. The simulator finds odometry wheels among the chassis parts as round wheels on the floor with a level axle that are named like odometry wheels or are much smaller than the drive wheels. A Pinpoint whose robot file leaves out its pod offsets takes them from these wheels.

\paragraph{Parameters.} \Cref{tab:params} lists the model’s main parameters, where each value comes from, and the experiment in \cref{sec:evaluation} that will test it. Apart from the motor datasheet values, the lens table from FIRST's SDK, the ARTIFACT mass from AndyMark's listing and the fitted HIVE, the values are estimates that have not been measured on a robot.

\section{Simulated Vision}\label{sec:vision}

The simulator renders camera images and runs FIRST's vision pipeline on them, its Java classes unmodified and its AprilTag detector built for PCs (see \emph{Detection} below); it does not compute detections from geometry (\cref{fig:vision-pipeline}). In our tests, the tag poses that FIRST's \code{AprilTagProcessor} solves from simulated frames agree with the true camera-to-tag positions to within 2~mm on every axis, and with the tags' orientations to within 1.7°, for four tag poses 0.70–0.76~m from a Logitech C920 lens model. The test prints every error and fails beyond 5~mm per axis or 3° of orientation. A team's VisionPortal code, processor settings and pose calculations run through the same code as on the robot.

\paragraph{Rendering.} A small software rasterizer written in Java draws each webcam's view. It draws z-buffered triangles with flat, textured or procedural floor shading, blends transparent surfaces back to front, draws balls as spheres, and interpolates texture coordinates with perspective correction. The image is split into bands of rows that are rendered on separate threads. The camera is an ideal pinhole with OpenCV's axis and pixel-center conventions \citep{hartley2004multiple,bradski2000opencv}, which is the model FIRST's pose solver assumes. The scene is built from the season pack's shapes, as the physics is; on the BIOBUZZ field it includes the HIVES with their tag36h11 AprilTags (IDs 30–45). It also contains the robots, drawn from their CAD meshes where they have them, and the balls.

\paragraph{Lens model.} Each simulated webcam takes its intrinsics from the SDK's built-in calibration table, for example the entry for the Logitech C920. FIRST's AprilTag processor finds the same entry from the webcam's USB vendor and product IDs. The renderer and the pose solver therefore use the same lens parameters, as on a robot with a calibrated webcam.

\paragraph{Timing.} Frames arrive at the camera's frame rate, 30 frames/s by default. Each frame shows the world as it was \code{latency\_\allowbreak{}ms} earlier (50~ms by default) and is stamped with that capture time, so code that compensates for camera latency can be tested.

\paragraph{Detection.} Frames pass through FIRST's Vision classes to the AprilTag C library that FIRST ships \citep{olson2011apriltag,wang2016apriltag,krogius2019flexible}, which we built from the same source for Windows, Linux on x86-64 and ARM64, and macOS on Apple Silicon and Intel \citep{openftc2026apriltag}, with one change: the detector's thread pool in the commit FIRST's release pins has a race, which crashed the simulator once on macOS CI, so the build applies upstream's later fix and one of ours. The tags it finds are unchanged: our tests report the same positions and errors to the last digit. OpenCV is version 4.10.0, the version the robot uses \citep{bradski2000opencv}, except on macOS, which uses 4.11.0: the 4.10.0 package for Apple Silicon links a camera library that it does not ship. The season's tag library groups the BIOBUZZ tags into FIRST's named clusters such as \code{RED SCORING}, and \code{AprilTagVisionTest} checks that this cluster's reported origin is at the CELL opening. On the DECODE field, where the GOAL tags are placed from the SDK's DECODE tag library to within 1~mm, FIRST's processor locates the camera from tag 24 to within 1~cm (the test allows 3~cm). The rest of the portal (camera states, \code{getFps()}, \code{stopStreaming()}, saving frames) is our own code. Exposure, gain, focus and white-balance settings are accepted and stored but have no effect on the image.

\paragraph{Missing effects.} The rendered frames have no lens distortion \citep{zhang2000flexible}, motion blur, sensor noise or lighting variation, so the millimeter agreement is a best case; a robot's camera will do worse. Adding these effects and randomizing them \citep{tobin2017domain} is future work (\cref{sec:limitations}).

\begin{figure*}[t]
\centering
\includegraphics[width=1.000\textwidth]{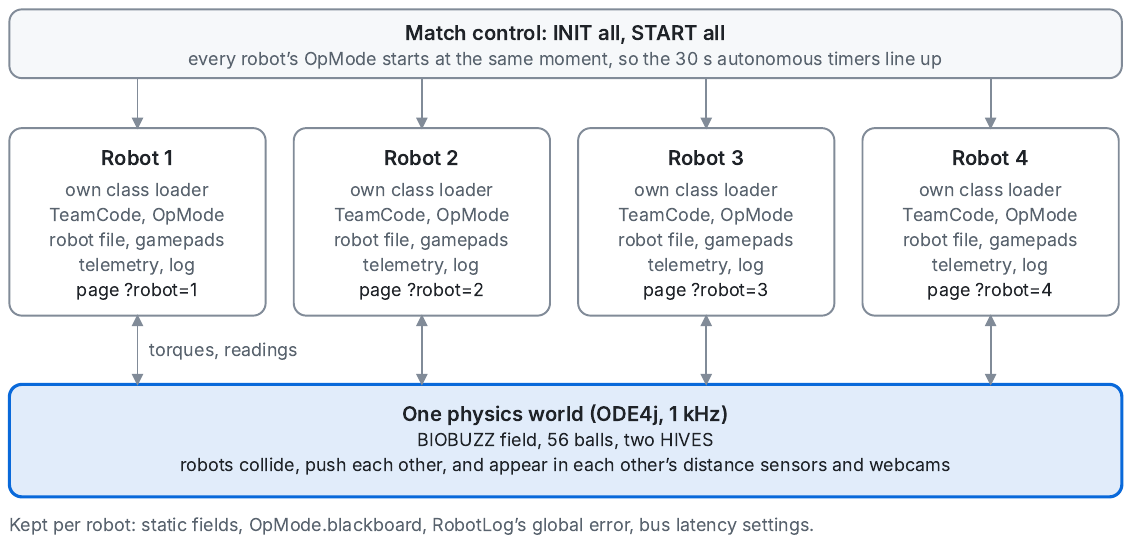}
\caption{\textbf{Four robots share one physics world, but each runs its own code in isolation.} Each robot is a separate Robot Controller, and everything inside its box belongs to it alone. The robots meet only in the physics world, where they collide and sense each other, and at the match start.}\label{fig:match-robots}
\end{figure*}

\section{Matches and the Driver Station}\label{sec:matches}

Up to four robots share one field, two per alliance. Each is a separate Robot Controller with its own TeamCode, OpMode, gamepads, telemetry and robot file (\cref{fig:match-robots}). Robots collide and push each other, and they show up in each other's distance sensors and webcams.

\paragraph{Isolation.} Each robot's TeamCode is loaded by its own class loader \citep{liang1998dynamic}, even when two robots run the same project. Static fields, \code{OpMode.\allowbreak{}blackboard}, \code{RobotLog}'s global error, the configured bus latency and saved settings are kept per robot, so one robot's code cannot affect another's, and two projects can contain classes with the same name. When a file is saved, only the robots running that project are rebuilt, and each rebuild waits until that robot's OpMode has stopped.

\paragraph{Matches.} \emph{INIT all} and \emph{START all} act on every robot at the same moment, so their 30-second autonomous timers stay in step. Starting spots come from the season pack, two per alliance: on BIOBUZZ the blue spots are the red ones rotated 180° about the field center, and on DECODE they are the red ones mirrored. On BIOBUZZ each simulated robot starts with its 4 pre-loaded POLLEN, and the pre-loads of robots that are not simulated go in their alliance's LOADING ZONE, as the manual specifies \citep{first2026biobuzz}.

\paragraph{Driver Station.} The browser page copies the Driver Station app: OpMode lists, INIT/START/STOP with the app's rules, telemetry (with its 250~ms transmission interval and HTML format), device readouts, the robot log and a camera preview. Error messages use the app's wording, for example \emph{User code threw an uncaught exception: IllegalArgumentException - Unable to find a hardware device with name ``left\_drive'' and type DcMotor.} Xbox and PlayStation controllers connect through the browser's Gamepad API, with rumble in Chrome and Edge, and the keyboard works as a fallback. Opening the page with \code{?robot=N} shows and controls only that robot, so each driver can have a separate screen; a page for a robot that is not on the field acts on no robot. Pages do not fight over the gamepads: controllers drive only from pages in sight, the keyboard only from the page in focus once a driving key is pressed there, a \code{?robot=N} page takes its controllers before a page showing every robot (the pages of one browser tell each other which they feed), and the server ignores one page's ``nothing pressed'' while another page holds a button or stick on that gamepad, which an idle tab left open from an earlier run had otherwise sent every 250~ms. A page lets go of its gamepads when it closes or loses its connection, and when the last page goes away every OpMode stops, as when a robot loses its Driver Station. Gamepads are assigned automatically only from controllers that the browser maps in its standard layout. Each robot's readout shows how many game pieces it holds against the season's limit. Each robot's card shows its TeamCode folder and battery voltage and has its own robot-file menu and STEP import (with one robot, the Driver Station's own card has them); a changed robot file takes effect only while that robot's OpMode is stopped. The season sets the human player's buttons and keys and the counts in the top bar, which holds only what the whole field shares. The page also opens a code editor beside the field (\cref{sec:teamcode}).

\section{Running, Editing and Deploying Team Code}\label{sec:teamcode}

The simulated robots run the team's own TeamCode, so the simulator has to offer the same programming interface as the robot. Its SDK has no class that FIRST's SDK 12.0 lacks, no public or protected member team code can use that FIRST's lacks, and its constants have FIRST's values. A test checks this for 111 stand-in classes and their 1,131 public and protected members: 1,116 are declared in FIRST's jars, and the other 15 are overrides of \code{equals}, \code{hashCode} or \code{toString}, constructors that take the simulator's internal types, which team code cannot name, and two documented exceptions (see below). So code that compiles against the simulator also compiles for the robot, with the same constants compiled into it.

\paragraph{Three kinds of code behind the API.} \Cref{tab:layers} lists them.

\begin{table*}[t]
\centering
\small
\caption{The three kinds of code behind the SDK's API.}\label{tab:layers}
\begin{tabularx}{\textwidth}{@{}>{\raggedright\arraybackslash}p{4.2cm}>{\raggedright\arraybackslash}p{5.0cm}L@{}}
\toprule
\textbf{Layer} & \textbf{Where it comes from} & \textbf{Examples} \\
\midrule
FIRST's own classes, run unmodified & Extracted at build time from the official RobotCore 12.0.0, Hardware 12.0.0 and Vision 12.0.0 packages on Maven Central & \code{AprilTagProcessor}, \code{ColorBlobLocatorProcessor}, navigation units and poses, matrices, camera calibration, \code{ElapsedTime}, \code{Range}, \code{AnalogInput}, \code{LED}, \code{RevBlinkinLedDriver}, \code{RevHubOrientationOnRobot} and the IMU's quaternion helper \\
The AprilTag detector FIRST ships & OpenFTC EOCV-AprilTag-Plugin 2.1.0: its Java wrapper from Maven Central, unmodified, and its C source compiled for PCs \citep{openftc2026apriltag} & tag36h11 detection and pose \\
Stand-ins, same packages and signatures & Written for the simulator & \code{HardwareMap}, \code{DcMotorImpl}, \code{LynxModule}, \code{GoBildaPinpointDriver}, \code{SparkFunOTOS}, \code{VisionPortalImpl}, \code{Gamepad}, telemetry \\
\bottomrule
\end{tabularx}
\end{table*}

We replace FIRST's code only where it touches Android or hardware. For example, the build takes all of FIRST's Vision package except \code{VisionPortalImpl}, the class that opens the camera, and supplies a simulator version of that one class. Stand-ins forward calls to an internal hardware layer (\code{ftcsim.\allowbreak{}hal}) that TeamCode may not import; the compiler rejects any TeamCode file that tries.

\paragraph{API conformance.} We check the API in the spirit of differential testing, which compares two implementations of one interface to find where they disagree \citep{mckeeman1998differential}. Here the two are the simulator's SDK and FIRST's published jars. \code{ApiConformanceTest} downloads the official RobotCore, Hardware and Vision 12.0.0 jars, with the EasyOpenCV jar they build on, and compares the public and protected members of every class TeamCode can see, and the values of their constants, which javac copies into the code that uses them, using \code{javap -protected -constants}. A member protected in the simulator may be public in FIRST's SDK, since code that compiles against the simulator still compiles for the robot, but a public one must be public there too. The test fails if the simulator has a class FIRST does not ship or a member FIRST does not declare, or if one side declares a class where the other has an interface. It leaves out \code{equals}, \code{hashCode} and \code{toString}, members whose signatures use the simulator's internal \code{ftcsim} types, which TeamCode cannot name, and the stand-ins for Android classes, which we checked by hand. It allows RobotCore's resource classes (\code{R}), which the Robot Controller app generates when it is built, and two documented exceptions, \code{HardwareMap}'s constructors without the OpMode manager that FIRST's takes, which team code never calls: one takes no arguments, and the other only the app's \code{Context}, through which the simulator gives each robot its own saved settings. When the test began comparing protected members and constants, it found two fields of \code{DcMotorImplEx} that are package-private in FIRST's SDK and \code{RobotLog}'s OpMode start and stop tags with other values; a gamepad trigger threshold of 0.2, where FIRST's is 0.5, had passed the earlier test for the same reason. All three are fixed.

\code{VisionLinkageTest} checks the other direction: it resolves every class, method and field that FIRST's Vision and RobotCore bytecode refers to. A missing stand-in then shows up as a failed test instead of a \code{NoSuchMethodError} in a team's OpMode.

\paragraph{Behavior checked against FIRST's code.} The API test compares signatures, not what the code does. We therefore compared the stand-ins' behavior with the SDK 12.0 source and fixed where they differed, among them the motor, sensor and servo cases in \cref{sec:robots}. A gamepad trigger counts as pressed from halfway, INIT resets the threshold, and START forgets presses made during INIT; each PlayStation button name has its own pressed and released edges; and an iterative OpMode gets its own copy of the gamepads before each \code{init\_loop()} and \code{loop()}, as FIRST's \code{OpMode} does, so they don't change while one runs. A LinearOpMode's \code{time} follows its runtime, and \code{telemetry} exists while the OpMode is constructed. Telemetry is cleared when data is added after \code{update()}, not by \code{update()} itself; it runs \code{Func}s and actions only when the transmission interval allows, never while the physics thread waits, formats numbers as FIRST's does and passes on what they throw. A servo's \code{setPulseWidth} sends the pulse as it is. \code{getBulkData()} refreshes the bulk cache, and VisionPortal's \code{stopStreaming()} and \code{resumeStreaming()} throw where FIRST's do. \code{HubMotorControllerTest}, \code{ServoTest}, \code{SensorTest}, \code{GamepadTest} and \code{TelemetryTest} check each case. The OpMode runner was checked the same way: an earlier OpMode's leftover thread cannot stop the next OpMode, an OpMode that ignores STOP is ended at its next hardware call and lets go of the gamepads, the next OpMode then gets fresh static fields, as after the app restarts on the robot, a slow OpMode constructor no longer freezes the field, and a failure on the physics thread is logged once while the field carries on.

\paragraph{Compilation.} TeamCode is compiled in-process with the Java compiler API at the Java 8 language level, which Android Studio uses for FTC projects. A file that uses something the simulator does not model, such as EasyOpenCV cameras or Android UI, is skipped and listed with the reason, and the rest of the project still runs: the compiler sets aside the files javac finds errors in and compiles again until what is left builds, so a project full of a missing library's errors still builds its other OpModes. Common SDK classes a robot uses, such as \code{AnalogInput}, \code{LED}, \code{RevBlinkinLedDriver}, \code{ReadWriteFile} and the helpers Blocks exports call, are there, most of them FIRST's own. So are the settings an OpMode saves with \code{hardwareMap.\allowbreak{}appContext.\allowbreak{}getSharedPreferences}, such as a taught arm position: they last from one run to the next, each robot keeps its own outside the team's project, as each robot does on its Control Hub, and they are stored in Android's file format, so a file copied off a Control Hub reads back. All 41 official FTC sample files bundled with the simulator compile without changes or skips, and the test suite runs several of them end to end (\cref{sec:verification}).

\paragraph{Editing in the page.} Teams can keep their usual editor, or edit TeamCode in the browser page beside the field, in a CodeMirror 6 editor \citep{haverbeke2026codemirror}. The editor shows the files of the robot whose Driver Station is on screen and opens the file of the OpMode selected there; FIRST's samples are listed, read-only as on the robot, only while the Driver Station lists them. A save writes the file in the team's project, the file Android Studio builds, and keeps its line endings. The editor will not open a file that is not valid UTF-8, which it could not save unchanged, and never creates a file through a link that points nowhere. It is refused if the file has changed on disk since the editor read it, so an edit made at the same time in Android Studio or VS Code is not silently overwritten. A save rebuilds every robot that runs the project at once, without waiting for the file watcher. The compiler reports each javac error with its start and end in the file, and the editor underlines it there. On the example projects (3 to 5 files) a rebuild after a save took 0.1 to 0.2~s, and the first build after starting 1.3 to 1.7~s, on the computer of the speed measurements in \cref{sec:robots}.

\paragraph{Save and run.} One button stops the robot's OpMode, saves every changed file of the project, as Android Studio's Run does, waits for the build that contains the saves, and then runs INIT and START on the OpMode declared by the file the button was pressed in, or on the one selected in the Driver Station if that file declares none. Each build request is numbered, and a save is answered with the number of the build that will contain it, so the page never starts code from a build that began before the save. A file with compile errors is not run, and its errors stay underlined.

\paragraph{Deploying to the robot.} The page also puts the code on the physical robot, as Android Studio's Run button does. After saving every changed file, the simulator runs the project's own Gradle wrapper with the task \code{:TeamCode:\allowbreak{}installDebug}, which builds the Robot Controller app with the team's code and installs it over ADB \citep{android2026adb} on the Control Hub or phone picked from the devices ADB sees, by USB or over the Control Hub's Wi-Fi; then it starts the app again. Gradle runs on the Java Development Kit (JDK) Android Studio would use: the project's own Gradle JDK setting, else Android Studio's bundled JDK, else \code{JAVA\_HOME}, the first of them that the project's Gradle version can run on; the Android SDK is found where Android Studio puts it. Without a robot, \code{assembleDebug} only builds the app. That check is worth having on its own: the simulator compiles TeamCode against the SDK's API, while the robot's build also runs Android's tools and the project's own dependencies. With several robots, each one deploys its own project to the device picked for it, one at a time. Deploy has been tested only against stand-ins for Gradle and ADB, not yet on a Control Hub (\cref{sec:verification}).

\begin{table*}[tp]
\centering
\footnotesize
\caption{The test classes for the SDK, the OpModes, the page and the tools: what each checks, and what it takes to pass (the others are in \cref{tab:tests2}).}\label{tab:tests}
\begin{tabularx}{\textwidth}{@{}>{\raggedright\arraybackslash}p{4.0cm}>{\raggedright\arraybackslash}p{5.2cm}L@{}}
\toprule
\textbf{Test class} & \textbf{What it checks} & \textbf{Pass criterion} \\
\midrule
\code{ApiConformanceTest} & Simulator SDK is a subset of the official SDK 12.0 jars & No extra class or member, and constants equal (111 classes, 1,131 public and protected members: 1,116 declared in FIRST's jars, 5 overrides of \code{equals}, \code{hashCode} or \code{toString}, 8 constructors that take the simulator's internal types, 2 documented exceptions) \\
\code{VisionLinkageTest}, \code{AndroidMatrixTest}, \code{CommonSdkApiTest}, \code{SharedPreferencesTest} & FIRST's bytecode resolves against the stand-ins; the \code{android.\allowbreak{}opengl.\allowbreak{}Matrix} stand-in computes correctly; common SDK calls (analog inputs, LEDs, Blinkin, files, thread pools) build and run; saved settings & Every reference resolves with the type, static-ness and access FIRST's code uses; matrix results match; the values flow; settings of every type written in Android's format, a file Android wrote read back, each robot's settings its own \\
\code{SampleOpModesTest} & Official samples compile and run & All 41 compile, one OpMode per sample file with one; \code{RobotAutoDriveByGyro\_\allowbreak{}Linear} ends within 0.15~m and 3° of its start \\
\code{CodeEditorTest}, \code{TeamCodeCompilerTest} & Saving from the page, error positions, other sites, two robots on one project; projects with many failing files & Line endings kept; stale saves, paths outside the source folders, links to nothing, non-Java files and samples refused; a file that is not UTF-8 is not opened; errors at their exact line and column; other sites refused; both robots rebuild; every file that compiles is built \\
\code{HubMotorControllerTest}, \code{ServoTest}, \code{SensorTest}, \code{GamepadTest}, \code{TelemetryTest}, \code{ImuTest} & The stand-ins behave as FIRST's SDK 12.0 code does: motor modes, enabling and PIDF, NaN commands, target tolerance, bulk cache, servo positions and pulse widths, sensor units and out-of-range readings, IMU angles and yaw reset, trigger threshold and button edges, gamepad copies per loop, telemetry clearing, formatting and transmission & Each case as in FIRST's code; IMU angles equal FIRST's for 300 random rotations in all 24 axis orders \\
\code{OpModeLifecycleTest}, \code{PhysicsLoopTest} & OpMode threads and STOP, fresh statics after an abandoned OpMode, iterative loop time, a LinearOpMode's \code{time}, failures on the physics thread, slow OpMode constructors, the physics loop's pauses (on Windows only) & A 3~ms \code{loop()} repeats, at the median, after more than 3.8~ms and less than 6~ms plus what \code{Thread.sleep(1)} takes on the machine; the field keeps running; on Windows, the physics loop's median pause is at most 4~ms \\
\code{WebServerTest}, \code{LauncherTest}, \code{OptionsTest}, \code{RobotFileTest} & Which requests the server answers, ports other programs hold, pages that leave or idle, the launch scripts, options and robot files & Requests not addressed to this computer and other sites' WebSockets refused; OpModes stop when the last page goes; an idle page's ``nothing pressed'' doesn't release a held gamepad; a JDK 17 or newer chosen by its version, Android Studio's too; the simulator runs from a copy no build rewrites; wrong options and robot files explained \\
\code{DeployTest} & Deploy, with stand-ins for Gradle and ADB & \code{installDebug} for the picked device, then the app restarts, also under a path with a space; \code{assembleDebug} without one; a failed build says why; a JDK the project's Gradle can run on \\
\code{ExampleOpModesTest} & Bundled BIOBUZZ examples: TeleOp, Pinpoint and Parking autonomous & Pinpoint auto drives its 20~in square and returns within 1.5~in (38~mm) and 3° of its start (observed: 0.56~in); Parking ends within 5~cm and 3° of its target, back half in the red LOADING ZONE (observed in two runs: 4 and 10~mm, under 0.5°); from the near end, middle and far end of the shooting range, the first 2 shots land in the CELL and the 3rd tips the HIVE \\
\bottomrule
\end{tabularx}
\end{table*}

\begin{table*}[tp]
\centering
\footnotesize
\caption{The test classes for physics, the game, vision and CAD: what each checks, and what it takes to pass.}\label{tab:tests2}
\begin{tabularx}{\textwidth}{@{}>{\raggedright\arraybackslash}p{4.0cm}>{\raggedright\arraybackslash}p{5.2cm}L@{}}
\toprule
\textbf{Test class} & \textbf{What it checks} & \textbf{Pass criterion} \\
\midrule
\code{DrivetrainPhysicsTest}, \code{RestDriftTest} & Speed, strafing, turning, \code{RUN\_\allowbreak{}TO\_\allowbreak{}POSITION}, wall contact, rest; the mirrored side; a two-motor \code{tank4} and wheels sharing a rotor; battery sag on start-up but not while braking; each hub's current & Forward and strafe 1.2–1.95~m/s, forward with under 1° of turn; spin 4–6~rad/s; RUN\_TO\_POSITION within 15 ticks; under 2~mm drift in 60 s at rest \\
\code{GameElementsTest} & Staging per manual 10.3.1, pushing, intake limit, slow, CR-servo and reversed intakes, launching, CELL containment, held balls on the robot file's spots; FLOWERS: the stack stays, the intake empties one from the bottom, a full robot bumps the bottom POLLEN out, a NECTAR stops on the middle ring, the robot stop holds a chassis but not an arm, sleeping POLLEN fall when what held them up goes & Counts exact; balls stay in or bounce off CELLS as specified; the intake takes all 4 POLLEN out of a FLOWER, and once the bottom one is gone at least 2 of the 3 above roll out; a chassis rests on the robot stop, an arm falls past it to the tiles; the top 2 sleeping POLLEN end on the tiles outside the FLOWER (without the fix, the lower one floated at 17.7~cm) \\
\code{HiveTipTest} & Calibration table (\cref{sec:field}), tip dumps the CELL & Every row as in \cref{sec:field} (fitted, so a regression check); a tip swings the HIVE all the way over, a hold leaves it on its stop \\
\code{MultiRobotTest} & Class-loader isolation, spots, pre-loads, pushing, synchronized START & Per-robot state independent \\
\code{SeasonsTest} & Every season pack loads and plays; on DECODE: staging, GOAL tags against FIRST's tag library, RAMP and GATE, human player, MOTIF; a robot file's alliance partner; AprilTag localization & Robot stays within 3~cm of its start spot and balls stay on the field; counts exact; tags within 1~mm of the library; camera within 3~cm (observed: within 1~cm) \\
\code{CadImportTest}, \code{CadMeshTest}, \code{WebcamSceneTest} & STEP and URDF examples read into links, joints, wheels and masses; detection from part names; odometry wheels not taken for drive wheels, drawn without colliding, and placing the Pinpoint's pods; collision boxes of a ribbed plate and a \(\Gamma\)-shaped frame (\cref{fig:collision-boxes}); reconversion; CAD robots drive, lift, aim, take in and launch; empty conversions refused; open parts' volume; one-sided URDF limits; a webcam's own frame near its lens & Detected model matches the spelled-out one within 3~mm; forward 1.2–1.95~m/s with under 1.5° of turn; on odometry pods 1~mm below the drive wheels, as far within 3\% and within 2° of straight as without them (observed: 0.763~m both ways); the plate's boxes within 2~mm of the plate, the frame's under 3 times its volume; hood within 1° of its servo; ball leaves within 2~cm of the flywheel rim \\
\code{AprilTagVisionTest}, \code{CameraStreamTest}, \code{VisionPortalBehaviorTest} & Tag poses from rendered frames, live view, portal lifecycle & Each tag position within 5~mm per axis and orientation within 3° (observed: within 2~mm and 1.7°); cluster origin within 10~mm \\
\bottomrule
\end{tabularx}
\end{table*}

\paragraph{Only the simulator's own page.} Code saved in the editor runs, in the simulator and on the robot, so the server answers only its own page. Any web page open in the same browser can send requests to a server on \code{localhost}. The server listens only on this computer's own addresses, 127.0.0.1 and [::1], and every request, static files included, must address it by this computer's name (\code{localhost}, 127.0.0.1 or [::1]). This stops a site whose domain name has been made to resolve to 127.0.0.1, an attack known as DNS rebinding \citep{jackson2007protecting}: its page would otherwise count as the server's own and could read robot files and their CAD, watch the webcams or upload a robot. Requests that read or change code, build, deploy or upload a CAD model must also carry a header of the simulator's own, which a page from another site cannot add without the browser first asking the server, which never agrees. Browsers let any site open a WebSocket, so the server also refuses WebSocket connections from other sites' pages: the state it streams includes compile errors that quote the team's code, and the messages it accepts drive the robots.

\section{Verification}\label{sec:verification}

The simulator has 34 JUnit test classes with 245 tests, and they run on Windows, Ubuntu and macOS for every push to the main branch and every pull request; one, the physics loop's pause (\cref{sec:robots}), runs only on Windows. \Cref{tab:tests,tab:tests2} list what each one checks and what it takes to pass. Two more classes hold the measurements in this report, the HIVE launch sweep (\cref{sec:field}) and E6 (\cref{sec:robots}); \code{gradlew :engine:experiment} runs them on demand, since they take minutes and their timings depend on the computer.

\paragraph{Continuous integration.} One GitHub Actions workflow per operating system runs the suite on JDK 21, plus JDK 17 on Ubuntu. Each run also starts the simulator through its launch script against a robot project whose path contains spaces. It then checks that TeamCode compiles with no files skipped and that the Driver Station page loads. Tests of loop timing compare with the machine's own \code{Thread.sleep(1)}, since a CI machine sleeps longer than a desktop.

\paragraph{Gaps.} The AprilTag native library is built for Windows, Linux on x86-64 and ARM64, and macOS. On Apple Silicon every test runs but the Windows-only one, while the Intel Mac and ARM Linux builds have not been run on such a machine. \code{DeployTest} replaces Gradle and ADB with scripts that print what they are asked to do, so it checks the simulator's side of a deploy but not an Android build or a Control Hub. All of these tests compare the simulator with itself or with FIRST's documents, not with a physical robot. \cref{sec:evaluation} plans that comparison.

\section{Evaluation Plan}\label{sec:evaluation}

The main question is how closely the simulation matches a real robot on a real field, in its motion, control loops, sensors and game elements. Apart from a first run of E6 on one computer (\cref{sec:robots}), none of these experiments has been run yet. We set out the methods and metrics here (\cref{tab:eval}), before collecting any results.

\begin{table*}[t]
\centering
\small
\caption{Planned experiments. Only E6 has had a first run, on one computer.}\label{tab:eval}
\begin{tabularx}{\textwidth}{@{}>{\raggedright\arraybackslash}p{0.6cm}>{\raggedright\arraybackslash}p{3.3cm}L>{\raggedright\arraybackslash}p{4.0cm}>{\raggedright\arraybackslash}p{1.2cm}@{}}
\toprule
\textbf{\#} & \textbf{Question} & \textbf{Method} & \textbf{Metrics} & \textbf{Needs} \\
\midrule
E1 & How close is the drivetrain to a real one? & Run the same scripted OpModes on the robot and in simulation: straight drive, strafe, spin, \code{RUN\_\allowbreak{}TO\_\allowbreak{}POSITION} steps & Velocity and position root-mean-square error (RMSE) over time; settling time; final pose error & Robot \\
E2 & Does tuning done in simulation hold on the robot? & Tune heading PID and a velocity PIDF in simulation only, deploy unchanged, repeat E1's runs & Tracking error on the robot versus in simulation; retuning needed & Robot \\
E3 & Do sensors read as on the robot? & Log IMU heading, Pinpoint odometry, distance and color readings, and AprilTag poses at measured positions, on both & Error against ground truth, robot versus simulation & Robot \\
E4 & Do game elements behave as on the field? & Launch POLLEN across the shooting range at set speeds and hood angles; load a HIVE ball by ball; take POLLEN out of a FLOWER with the intake & Landing-point error; balls needed to tip the HIVE; POLLEN that roll out of a FLOWER on their own, simulation versus field & Robot, HIVE \\
E5 & Which modeling choices matter? & Turn off one model at a time: bus latency, bulk caching, anisotropic wheel friction, battery sag; swap the hand-written robot description for the CAD import & Change in loop period and in E1–E2 metrics & E1 data \\
E6 & Does it run in real time? & Time the physics step and webcam rendering with 1–4 robots, described by hand and from CAD, and all of a season's game pieces & Real-time factor; render ms per frame by resolution & — \\
E7 & How much real team code runs in it? & Compile a sample of public FtcRobotController team repositories built against SDK 12.0 & Share of files compiled and of OpModes that start without error; skip reasons ranked & — \\
E8 & Does it help students? & Two groups write the same autonomous, one using the simulator first & Time to a working autonomous on the robot; bugs found at the field & Robot \\
\bottomrule
\end{tabularx}
\end{table*}

E1 and E2 are the main experiments. E2 answers the question teams care about most: do gains tuned in simulation work on the robot without retuning? E1 helps explain E2's outcome, and E5 shows which parts of the model are worth their cost.

E3 and E4 extend the comparison to sensors and game elements, which decide whether autonomous routines and scoring shots behave the same on the field. E4 needs a HIVE built to FIRST's field drawings.

E7 measures compatibility with real team code, not fidelity. Repositories would be sampled by a stated rule and reported in aggregate, without naming teams. E8 involves human participants and needs approval from an institutional review board before any data is collected.

\section{Limitations and Future Work}\label{sec:limitations}

The main limitation is that the simulator has not yet been compared with a physical robot; experiments E1–E4 in \cref{sec:evaluation} are meant to do that. The others are modeling assumptions and features not yet modeled.

\paragraph{Modeling assumptions.} Motors follow a straight torque–speed line, and the battery is a single internal resistance with a lag (tested by E1 and E5). Mecanum rollers are replaced by one friction direction per contact, and ODE approximates the friction at each contact (E1, E5). Hub command and I2C read times are fixed per robot instead of varying with bus load (E5). Webcams are ideal pinholes with no noise (E3). A STEP robot's mass is spread over its parts by volume unless the robot file gives link masses, and its parts collide as fitted boxes, at most 16 to a part, which can still fill space the part leaves empty (E5). The HIVE is fitted with one parameter, and 2 launched POLLEN still tipped it at 5 of the 46 settings that landed them, in a sweep run before the battery change (E4). POLLEN roll out of a FLOWER because the BIOBUZZ pack pushes them, not through contact alone (E4). When the computer cannot keep up, the physics lags the wall clock that OpModes use, so heavy scenes can behave differently on slower machines (E6).

\paragraph{Not modeled.} MATCH scoring, in either season; sounds; Limelight and OctoQuad; legacy BNO055 and Modern Robotics sensors; switchable webcams; cameras opened directly through EasyOpenCV; lens distortion, motion blur and noise in webcam images; materials and mates in CAD models. OpModes that use an unmodeled device are skipped at build time with the reason, so the rest of a project still runs.

\paragraph{Platforms.} The physics, compiler and Driver Station are pure Java or browser code, and STEP files are converted in the browser by WebAssembly, or by native OpenCascade when they are too big for it. The AprilTag native library is built for Windows, Linux on x86-64 and ARM64 (glibc 2.17 or newer) and macOS, but has run only on Windows and Linux on x86-64 and on Apple Silicon.

\paragraph{Editing and deploying.} Deploy has not yet installed code on a Control Hub or phone; it has run only against stand-ins for Gradle and ADB. The page's editor highlights Java and shows compile errors, but it offers no code completion or navigation; teams who want those keep using Android Studio or VS Code, which work on the same files.

\paragraph{Future work.}\mbox{}

\begin{enumerate}
\item \textbf{Camera realism.} Add lens distortion from each webcam's calibration coefficients \citep{zhang2000flexible}, motion blur from the robot's speed during exposure, and sensor noise. Randomizing these on each run \citep{tobin2017domain} would test vision code against the kind of variation a real camera produces.
\item \textbf{Headless batch runs.} Run OpModes faster than real time without the browser, for regression tests of team code and for automated tuning of gains.
\item \textbf{Scoring.} Score a MATCH from each season's game state (the HIVES in BIOBUZZ; the RAMPS and the MOTIF in DECODE) so autonomous routines can be compared by points.
\end{enumerate}

\section{Conclusion}\label{sec:conclusion}

We have described a simulator for the 2026–27 FTC game, BIOBUZZ. Up to four robots, each running its team's own code, play on a physics model of the field with HIVES calibrated to FIRST's setup guide. Teams can edit that code beside the field, and the same page deploys it to the robot through the project's own build, though so far only against stand-ins for the build tools. Robots can be imported from their CAD models, and the game lives in a season pack, so the previous season's game, DECODE, runs on the same engine. The models of motors, hub firmware, hardware-call timing, sensors and webcams are meant to let teams tune control code before they have a working robot. Our tests check these models against FIRST's documents and against the simulator's own invariants. The SDK's 111 classes add nothing team code can use to FIRST's (1,116 of their 1,131 public and protected members are declared in FIRST's jars), all 41 of FIRST's sample files bundled with the simulator compile unmodified, the HIVE meets every “Necessary” row of FIRST's table, and simulated AprilTag positions are within 2~mm of ground truth. How well they match a physical robot is still unknown, and \cref{sec:evaluation} describes how we plan to measure it.

\section*{Availability}

The source code is at \href{https://github.com/Springphy-AI/ftc-sim}{github.com/Springphy-AI/ftc-sim} under the MIT license; the third-party files bundled with it keep their own licenses, which its README lists. It needs JDK 17 or newer; continuous integration runs JDK 21 on Windows, Ubuntu and macOS and JDK 17 on Ubuntu. AprilTag detection needs Windows, Linux on x86-64 or ARM64, or macOS. \code{gradlew test} runs the test suite of \cref{sec:verification}, and \code{-{}-{}season decode} starts the simulator on the DECODE field. This report describes the main branch as of commit f3b1553 (2026-11-30); no release has been tagged yet.

\bibliographystyle{unsrtnat}
\bibliography{ftcsim-references}

\end{document}